\documentclass[sigconf,nonacm]{acmart}

\renewcommand\footnotetextcopyrightpermission[1]{}
\setcopyright{none}

\graphicspath{{figures/}}
\usepackage{tabularx}
\usepackage{multirow}
\usepackage{listings}

\definecolor{muted}{HTML}{8A8F98}
\definecolor{accentblue}{HTML}{2A6FD6}
\definecolor{accentred}{HTML}{E0453A}

\newcommand{\enc}{\mathrm{enc}}
\newcommand{\dec}{\mathrm{dec}}
\newcommand{\rec}{\mathrm{rec}}
\newcommand{\lerp}{\mathrm{lerp}}
\newcommand{\lost}[1]{\,{\color{muted}\scriptsize(#1)}}

\begin{document}

\title[What Does the Latent Space of a Weight-Space Foundation Model Support?]{What Does the Latent Space of a
Weight-Space Foundation Model Support?}
\subtitle{A Capability Study of Theta on Models It Never Saw}

\author{Quan Mai\textsuperscript{1,2}}
\affiliation{%
  \department{\textsuperscript{1}Applied AI, Walmart Inc.}
  \country{}
}
\affiliation{%
  \department{\textsuperscript{2}University of Arkansas}
  \country{}
}
\email{quanmai@uark.edu}

\renewcommand{\shortauthors}{Mai}

\begin{abstract}
Weight-space foundation models encode trained networks into a learned latent space in which, their authors suggest,
models can be compared, refined, optimised and perhaps sampled. We study Theta, which its authors describe as the first foundation model of neural
networks: a transformer variational autoencoder over weights, pretrained on 50,000 Hugging Face
models. We ask whether operations in its latent space, including merging and auditing, which its authors do not claim,
are easier than on weights, using the released 200M, 1B and 3B checkpoints on held-out vision models and a small GPT-2-style model.
Theta reconstructs held-out networks, improves with scale, interpolates nearly losslessly within a close lineage, and, as a
positive control confirms, trains a CNN from its latents in 2.8$\times$ fewer steps than Adam on weights at its published rate (Theta-200M; 1.9--2.2$\times$ at 1B and 3B). Beyond that,
\emph{its latent space follows weight geometry}. (i)~It does not canonicalise permutations: a model's fingerprint rarely
retrieves its permuted copy (0 of 20 on a ViT, against 6 of 20 for raw weights), while a cheap permutation-invariant
fingerprint retrieves every copy. (ii)~Where weight interpolation works, the decoder adds a barrier of its own: on CNN
pairs that share early training, weights lose none of the endpoints' above-chance accuracy at the midpoint while latents
lose 22--47\%, and along language-model training runs weights lose at most 2\% while exact-endpoint latent paths lose up
to 59\%, more with larger Theta. (iii)~Fitted latent priors and text-to-classifier generators at best match their weight-space twins. A preliminary auditing study finds cheap spectral statistics matching Theta at 160$\times$ lower cost. We
conjecture that these limits stem from Theta's per-row, windowed reconstruction design rather than its scale, and we identify
evaluation pitfalls that can reverse such conclusions.
\end{abstract}


\maketitle

\section{Introduction}
\label{sec:intro}

Treating trained networks as a data modality has progressed from small model zoos~\cite{schurholt2022model} to generalist
encoders such as SANE~\cite{schurholt2024towards} and learned optimisers that nowcast
training~\cite{knyazev2025accelerating}. Theta~\cite{knyazev2026thetapaper}, which its authors describe as the first foundation model of neural networks~\cite{knyazev2026theta},
scales this line of work to 50,000 models and 3B parameters; we call such models weight-space foundation models. It
cuts weight matrices row-wise into 256-value tokens, encodes them into 128-dimensional latents per token, and decodes them
conditioned on language-augmented positional embeddings (LAPE) and, optionally, a text description of the model. The
authors deliberately avoid architectural permutation equivariance, arguing that with 2,345 architecture classes (among the
41,479 training models that declare one), symmetry is better learned from data and compute.

Theta's authors point to fingerprinting and lineage across a model hub, model search, sampling functional networks from
the latent space, and generating a model for a given dataset~\cite{knyazev2026theta}. The wider weight-space literature
adds merging~\cite{ainsworth2023git,navon2024equivariant} and weight-based auditing~\cite{xu2021detecting,kolouri2020universal};
Theta's post does not mention them, its paper lists merging as untested and does not discuss
auditing~\cite{knyazev2026thetapaper}, and we test them as natural extensions. All of these uses depend on the
\emph{geometry} of the latent space. Do functionally equivalent networks map to nearby points? Do latents compose? Is a
simple operation in latent space better than the same operation on weights?

This paper is a capability study, not a replication of Theta's headline results. It tests one design choice the post
argues for explicitly (learning symmetries implicitly), two aspirations the post floats (fingerprinting models across a hub, sampling
networks instead of training them), one loosely related vision (generating a model for a given dataset), and one
extension the post never mentions (weight-only auditing); Table~\ref{tab:claims} maps each study to the post. It is closest
in spirit to work that challenges an assumption shared across a field~\cite{locatello2019challenging}: here, that a learned
latent space makes operations on trained networks easier than working on raw weights. Our thesis is that \textbf{operations in Theta's latent space are no
easier than the same operations on weights, because its geometry follows weight geometry.} Every experiment pairs a
latent-space operation with its weight-space twin, uses the public checkpoints, runs on one laptop, and evaluates on zoos
that Theta did not see in training. Table~\ref{tab:summary} summarises the four studies.

\paragraph{What holds up.} Theta reconstructs held-out networks, and better with scale (ViT top-1 30\% $\to$ 64\% from
200M to 1B). Interpolating between a model and its own fine-tunes in latent space is nearly lossless, which supports its
lineage use case. Generators trained through its decoder come within about a point of generators trained on weights, and
training a network in its latent space takes 1.9--2.8$\times$ fewer steps than on weights, in line with the
1.7--2.8$\times$ that Theta's authors report (Section~\ref{sec:control}). Its features detect single-layer backdoors without the parent model.

\paragraph{What does not, in our tests.} Latent averaging does not replace alignment, unconditional sampling does not
yield working networks, linear generators do worse in latent space, and our auditing test is too small to show any advantage over
cheap statistics.

\paragraph{Contributions.}
\begin{itemize}
  \item A symmetry probe and a merging study across three Theta scales, with a residual correction that makes latent
  endpoints exact and a normalised barrier that controls for lossy reconstruction (Section~\ref{sec:symmetry}).
    \item A positive control that reproduces the release post's latent-space training result (Section~\ref{sec:control}),
  and a fingerprinting test showing that a permuted copy of a model is not retrieved (Section~\ref{sec:fingerprint}).
  \item Evidence, from controlled sweeps within each of two architectures (20 CNN and 12 ViT pairs, Figure~\ref{fig:distance})
  and along the training runs of a language model (12 pairs, Table~\ref{tab:lm}), that latent
  interpolation is lossless within a close lineage but degrades with endpoint distance faster than weight interpolation,
  and a conjecture tying this to per-row, windowed reconstruction.
  \item Controlled comparisons of latent and weight targets for sampling (Section~\ref{sec:prior}), text-conditioned
  generation (Section~\ref{sec:generation}) and weight-only auditing (Section~\ref{sec:auditing}).
  \item Seven evaluation pitfalls for weight-space models, each of which changes a conclusion in this paper when it is
  ignored (Section~\ref{sec:lessons}).
\end{itemize}

\paragraph{Scope.} All experiments use small models: vision models of 14.7k--21M parameters and a 7.75M-parameter
GPT-2-style language model. Our conclusions concern this regime and may not carry over to large language models,
which make up a large part of Theta's training collection, or to its native text pathway
(Section~\ref{sec:limitations}).

\begin{table*}[t]
  \caption{Claim map. What Theta's release post demonstrates, suggests or does not mention, and how each study here relates
  to it. Quotations are from the post~\cite{knyazev2026theta}; where the arXiv paper~\cite{knyazev2026thetapaper} adds to it, we say
  so. We do not test the post's demonstrated results other than
  reconstruction and scaling (Section~\ref{sec:setup}) and latent-space training (Section~\ref{sec:control}).}
  \label{tab:claims}
  \small
  \begin{tabularx}{\textwidth}{@{}l X X l@{}}
    \toprule
    Our study & What the post says & Status in the post & Relation to it \\
    \midrule
    Symmetry (Sec.~\ref{sec:symmetry}) & ``We therefore let Theta learn the symmetries implicitly''; the benefit of built-in
      invariance ``shrinks as data and compute grow''. The paper does not report how permuted copies are embedded (\S7). &
      Design argument & Direct test \\
    Fingerprinting (Sec.~\ref{sec:fingerprint}) & Pooled embedding as ``a compact fingerprint that can be compared, searched, and
      clustered''; ``fingerprinting models across a hub''. & Demonstrated at domain level (94\% nearest neighbour), lineage as
      vision & Test of the vision \\
    Merging (Sec.~\ref{sec:merging}) & Not discussed (merges appear only as 0.5\% of Hub models); the paper lists merging as
      untested (\S7). & Absent & Extension, used to test symmetry \\
    Sampling (Sec.~\ref{sec:prior}) & ``sampling functional networks from the latent may make training of neural networks
      practically obsolete''. The paper never samples from the prior (\S7). & Aspiration & Test of the aspiration \\
    Text $\to$ classifier (Sec.~\ref{sec:generation}) & ``We focus on unconditional generation''; text conditioning ``helps guide
      pretraining''. & Not demonstrated & Extension \\
    Auditing (Sec.~\ref{sec:auditing}) & Not discussed. & Absent & Extension \\
    Latent-space training (Sec.~\ref{sec:control}) & Adam on latents reaches 66\% on a 14,666-weight CNN in 2.8$\times$ fewer steps (Theta-200M, with the shell constraint). &
      Demonstrated & Replication, used as a positive control \\
    \bottomrule
  \end{tabularx}
\end{table*}

\begin{table*}[t]
  \caption{The four studies at a glance. Each row compares an operation in Theta's latent space with the same operation on
  weights. Appendix~\ref{app:motivation} describes how each question arose from the previous answer.}
  \label{tab:summary}
  \small
  \begin{tabularx}{\textwidth}{@{}l X l l@{}}
    \toprule
    Study & Finding & Key number & Verdict \\
    \midrule
    1. Symmetry and merging & Permuted copies are not mapped together; latent interpolation works within a close lineage
      but adds a barrier wherever weight interpolation works, and latent OT is a worse alignment cost than weights. &
      Shared-training pairs lost: latents 22--47\%, weights 0\% & No advantage \\
    2. Sampling & $\mathcal{N}(0,I)$ samples are near-empty networks; a prior fitted to latents works only where a weight-space
      fit already works, and worse. & Mode-connected pairs: latents 37\%, weights 58\% & No advantage \\
    3. Text $\to$ classifier & Linear generators fail in latent space; trained through the decoder, latents come within
      about a point of weights at about $25\times$ the cost. & Seen classes: latents 66.1\%, weights 67.3\% & Near parity \\
    4. Weight-only auditing (preliminary) & Theta flags single-layer backdoors without the parent, but spectral statistics
      reach the same ceiling 160$\times$ cheaper; too small to rank methods. & AUROC (5 vs 5): Theta 1.00, spectral
      1.00 & Inconclusive (ceiling) \\
    \bottomrule
  \end{tabularx}
\end{table*}

\section{Related Work}
\label{sec:related}

\paragraph{Representing weights.} Model zoos~\cite{schurholt2022model} enabled learning from populations of trained
networks. One line builds permutation symmetry into the architecture, through equivariant
layers~\cite{navon2023equivariant,zhou2023permutation} or graph networks over the computation
graph~\cite{lim2024graph,kofinas2024graph}. Another learns representations from data with augmentation, as in
hyper-representations and SANE~\cite{schurholt2024towards,schurholt2022hyperrepresentations}. Theta scales the second
approach to thousands of architectures; our results probe what that choice gives up.

\paragraph{Alignment and merging.} Linear mode connectivity holds once permutation symmetry is accounted
for~\cite{entezari2022role}. Git Re-Basin~\cite{ainsworth2023git}, REPAIR~\cite{jordan2023repair} and learned equivariant
alignment~\cite{navon2024equivariant} make weight interpolation work across seeds; ZipIt!, task arithmetic and
TIES~\cite{stoica2024zipit,ilharco2023editing,yadav2023tiesmerging} merge fine-tunes, and OT fusion aligns neurons
by optimal transport~\cite{singh2020model}. LS-Merge~\cite{soro2026lsmerge} merges LLM fine-tunes by interpolating in the
latent space of a weight autoencoder, with OT to align latent distributions across model families. Our merging study asks
whether a learned latent space can replace explicit alignment between independently trained networks.

\paragraph{Generating weights.} Densities fitted to hyper-representations can sample functional models from small
zoos~\cite{schurholt2022hyperrepresentations}; G.pt~\cite{peebles2022learning} and parameter
diffusion~\cite{wang2024neural} generate parameters directly; and classifier weights have long been predicted from class
semantics~\cite{frome2013devise,ba2015predicting}. We compare latent and weight targets under identical generators rather
than proposing a new generator.

\paragraph{Auditing from weights.} Backdoor updates leave spectral traces~\cite{tran2018spectral}, and meta-classifiers
such as MNTD and Universal Litmus Patterns detect trojans from model behaviour on learned
queries~\cite{xu2021detecting,kolouri2020universal}. Localised editing~\cite{meng2022locating} suggests how detected edits
might be repaired.

\paragraph{Evaluation studies.} Careful re-tests of popular claims have repeatedly found that controls, baselines and
metric choices explain much of a reported
effect~\cite{recht2019imagenet,schaeffer2023emergent,locatello2019challenging,musgrave2020metric}. We apply the same
discipline to a different kind of study: not a replication of Theta's results, but a test of which downstream operations
its latent space supports.

\section{Setup}
\label{sec:setup}

\paragraph{Models.} Theta-200M, 1B and 3B via the official inference library (\texttt{wsl-theta} 1.0.2; Hugging Face
revisions \texttt{1ca50ef}, \texttt{93e5337}, \texttt{c77103e}). Encoding uses the posterior mean. ``Refined'' latents
use the authors' recipe: 10 data-free Adam steps (learning rate 0.05) on the latents to minimise token reconstruction
error~\cite{knyazev2026thetapaper}.

\paragraph{Zoos.} SmallCNN (14.7k parameters, the architecture of Theta's latent-optimisation notebook) trained on
CIFAR-10 from seeds 0--7 (65.8\%), plus four pairs that share the first 20\% of training. The released held-out ViT-Small
zoo (21.3M parameters, 10 seeds, 85.4\%; revision \texttt{c199795}), plus clean fine-tunes of five of its models from the
auditing study. A CIFAR-100 task zoo of 300 SmallCNNs fine-tuned from a shared base (Section~\ref{sec:generation}).
The released held-out GPT-2 zoo (Section~\ref{sec:lm}): 10 language models with GPT-2's architecture and tokenizer
(6 layers, width 128, 7.75M parameters), trained from scratch on LM1B with different seeds, Muon learning rates and
schedules, 50 checkpoints each (revision \texttt{84ac019}).

\paragraph{Hardware and software.} One Apple M4 Pro laptop (48\,GB) using the MPS backend; Python 3.13, PyTorch 2.15,
timm 1.0.32.

\paragraph{Reconstruction quality and distribution shift.} Theta reconstructs our models imperfectly: SmallCNN at
26--41\% accuracy (65.8\% for the trained models) and the ViT at 64\% with Theta-1B (85\%). One might therefore read every
negative result as ``Theta is weak on these models''. Three design choices guard against that reading. First, every
latent operation is compared with the same operation on weights, so the question is relative. Second, interpolation
barriers are normalised by endpoint quality (Eq.~\ref{eq:lost}) and we report variants with exact endpoints. Third, the
ViT-S zoo is the held-out evaluation zoo released by Theta's authors, on which Theta-1B reconstructs well, and every ViT
result agrees with the CNN results. SmallCNN is the architecture of Theta's own latent-optimisation notebook.
On the GPT-2 zoo (Section~\ref{sec:lm}) reconstruction is far from the originals (6.7--9.3 nats against 4.7), so plain
latent paths there have little left to lose; we rely on the exact-endpoint path, whose endpoints are the original models.

Neither model uses BatchNorm (SmallCNN has convolutions and a linear head; the ViT uses LayerNorm), so Theta's
BatchNorm-recalibration step for refinement does not apply.

\paragraph{Sanity checks.} Reconstruction is insensitive to state-dict key order: alphabetical (safetensors) versus
canonical module order differs by under one point on ViT (Theta-1B: 63.3\% vs 64.1\%). Theta-1B reconstructs the
held-out ViT far better than Theta-200M (64\% vs 30\% top-1, from 85\%; the paper reports 64.1\% and 39.2\% from
85.1\%~\cite{knyazev2026thetapaper}), consistent with its scaling claims. We could not reproduce the paper's 39.2\% at 200M: across three zoo models our pipeline gives 27--31\%, and the
library's own encode and decode, which do not trim window padding, give 8--21\%; at 1B our result matches theirs.
Theta's native text pathway expects embeddings from Qwen3-Embedding-8B (named in the inference library's
documentation; neither the release post nor the paper names the text encoder); institutional restrictions on that model prevented us from using it; we probe the channel with random and optimised vectors and train our own text-conditioned generators with an
open MiniLM encoder~\cite{wang2020minilm}.

\section{A Positive Control: Training in the Latent Space}
\label{sec:control}

Before testing new uses we check that our pipeline reproduces a result the release post and paper demonstrate. They train a
network by running Adam on Theta's latents instead of its weights, reading the weights off the frozen decoder at every
step. On a 14,666-weight CNN it reaches 66\% CIFAR-10 test accuracy in a median 2,822 steps against 7,934 for Adam on the
weights, $2.8\times$ fewer. The release notebook specifies the protocol, which we follow: the same SmallCNN from a random
initialisation, the same training subset, Adam with learning rate $3\cdot10^{-3}$ on weights and 0.03 (0.02 for 3B) on
latents, which are projected onto the prior's shell for the first 1,500 steps, weights decoded as
$w_0 + \dec(z) - \dec(z_0)$ so that both runs start from the identical network, evaluation every 10 steps and at most
10,000 steps. We run it on our laptop (MPS rather than CUDA) with seeds 2001--2006 for Theta-200M, 2001--2003 for 1B and
2001--2002 for 3B.

\begin{table}[t]
  \caption{Steps for Adam to reach 66\% test accuracy on SmallCNN, from the same random initialisation: on the weights and
  on Theta's latents (medians over seeds). Per-seed speed-up ranges in the last column. With the shell constraint, the Theta
  paper reports 2,822, 4,614 and 3,534 latent steps for 200M, 1B and 3B against 7,934 for Adam ($2.81$, $1.72$ and
  $2.25\times$)~\cite{knyazev2026thetapaper}; against Adam at a tuned rate (5,804 steps) these are $2.1$, $1.3$ and $1.6\times$.
  One weight run (seed 2002) did not reach
  66\% within 10,000 steps and counts as 10,000, so its speed-up is a lower bound.}
  \label{tab:control}
  \small
  \setlength{\tabcolsep}{4pt}
  \begin{tabular}{@{}lrrrrr@{}}
    \toprule
    Theta & Seeds & Weights & Latents & Speed-up & Per seed \\
    \midrule
    200M & 6 & 7,970 & 2,830 & $2.8\times$ & 2.2--3.9 \\
    1B   & 3 & 8,120 & 4,380 & $1.9\times$ & 1.5--2.4 \\
    3B   & 2 & 9,060 & 4,115 & $2.2\times$ & 1.9--2.5 \\
    \bottomrule
  \end{tabular}
\end{table}

The 200M result matches the authors' ($2.82\times$ against $2.81\times$), which supports that our tokenisation, encoding,
decoding and training code use Theta as intended (Table~\ref{tab:control}). At 1B and 3B our speed-ups
($1.9$ and $2.2\times$, on 2--3 seeds) are close to theirs ($1.72$ and $2.25\times$), and our 3B latent runs need a
median 4,115 steps against their 3,534. Like theirs, our weight baseline uses the published learning rate; the authors
also report Adam at a tuned rate, which needs 5,804 steps, so the speed-ups over tuned Adam are smaller ($2.1$, $1.3$
and $1.6\times$), and a randomly initialised decoder (without the shell constraint) needs 5,656 steps, about as many as
tuned Adam~\cite{knyazev2026thetapaper}. The pretrained decoder is what helps. This is an optimisation result from a random initialisation: Theta's decoder is a good space in which to run
gradient descent. It does not conflict with our other findings, since training through the decoder is also what brings our
generators to near parity with weight-space ones (Section~\ref{sec:generation}); it does not show that latents make
merging, sampling or linear generation easier. It also exposes a tension. Latent optimisation reaches 66\%, but
posterior-mean encodings of already trained CNNs decode at only 26--41\%, so the decoder can represent good CNNs while the
encoder does not map trained ones there.

\section{Symmetry and Merging}
\label{sec:symmetry}

\emph{Question 1.} Does Theta's implicitly learned symmetry make functionally equivalent networks close in latent space,
and therefore mergeable?

\subsection{Probe}
Permuting a network's hidden units leaves its function unchanged. For a network $w$ and a permuted copy $Pw$, we measure
\begin{align}
  \text{equivariance ratio} &= \frac{\lVert P^{-1}\rec(Pw) - \rec(w)\rVert}{\lVert \rec(w) - w\rVert}, \label{eq:equi}\\
  \text{canonicalisation ratio} &= \frac{\lVert \rec(Pw) - \rec(w)\rVert}{\lVert Pw - w\rVert}. \label{eq:canon}
\end{align}
The equivariance ratio is 0 for perfectly equivariant errors and $\sqrt{2}$ for uncorrelated errors of equal size, since
then $\lVert e_1 - e_2\rVert = \sqrt{2}\lVert e_1\rVert$; we verified the equal-norm part ($R^2$ is identical for $w$ and
$Pw$). The canonicalisation ratio is compared with the value an exactly equivariant decoder with Theta's shrinkage would
give.

\begin{table*}[t]
  \caption{Symmetry probe. CNN: 8 models $\times$ 3 random permutations; ViT: 3 models. Cosines are between pooled Theta
  embeddings. The canonicalisation ratio matches the equivariant-only reference at every scale.}
  \label{tab:probe}
  \small
  \begin{tabular}{@{}llrrrrr@{}}
    \toprule
    Zoo & Theta & $R^2$ rec / rec($Pw$) & Equivariance (Eq.~\ref{eq:equi}) & Canonicalisation, obs.\ / equivariant & $\cos(w, Pw)$ &
      $\cos(w, \text{other seed})$ \\
    \midrule
    CNN   & 200M & 0.888 / 0.885 & 1.25 & 0.960 / 0.967 & 0.855 & 0.846 \\
    CNN   & 1B   & 0.860 / 0.860 & 1.12 & 0.859 / 0.861 & 0.867 & 0.856 \\
    CNN   & 3B   & 0.896 / 0.892 & 1.22 & 0.910 / 0.920 & 0.802 & 0.805 \\
    ViT-S & 200M & 0.775 / 0.775 & 1.03 & 0.783 / 0.784 & 0.919 & 0.930 \\
    \bottomrule
  \end{tabular}
\end{table*}

Theta reconstructs permuted networks exactly as well as unpermuted ones, so it is not biased toward ``natural'' unit
orderings (Table~\ref{tab:probe}). It does not canonicalise them: the canonicalisation ratio equals the equivariant-only
reference at every scale, and a permuted copy is no closer in embedding space than an independently trained model (on ViT
it is farther). Nor are its errors equivariant: ratios of 1.03--1.25 are much closer to $\sqrt{2}$ than to 0. The
accurate description is that Theta's latents \emph{follow} the permutation. Aligning two networks with Git Re-Basin weight
matching~\cite{ainsworth2023git} reduces their latent distance by about 12\% (177 $\to$ 157), mirroring the reduction in
weight distance (about 14\%). Latent geometry tracks raw weight geometry.

\subsection{Implication for Fingerprinting}
\label{sec:fingerprint}

The release post calls the pooled embedding ``a compact fingerprint that can be compared, searched, and clustered'' and
lists ``fingerprinting models across a hub'' as potential. Its demonstrated result is at the level of domain and family
(a model's nearest neighbour is from the same domain 94\% of the time), which we do not test. Their paper also reports a
baseline on raw weight tokens: 89.5\% same domain and 86.0\% same family, against 94.3\% and 90.9\% for
Theta-3B~\cite{knyazev2026thetapaper}. On the authors' own headline task, the latents therefore add about five points over the
weights they encode. Our probe implies that a
fingerprint cannot identify a model once its hidden units are reordered, an operation that leaves the function unchanged.
Theta's paper notes that it does not report how such equivalent networks are embedded~\cite{knyazev2026thetapaper}; we test this
directly. The gallery holds the original models (8 CNN seeds; the 10 ViT zoo models). Queries are permuted
copies of gallery models (5 random permutations per CNN, 2 per ViT) and, for the ViT, clean fine-tunes of five gallery
models. Retrieval returns the gallery model whose mean-pooled latent has the highest cosine similarity to the query's. The
weight-space twin retrieves with the cosine of the flattened weights. As a reference we add a fingerprint that is
invariant to permutation by construction: the sorted singular values of every weight matrix (convolution kernels reshaped
to output $\times$ rest) and the sorted entries of every vector.

\begin{table}[t]
  \caption{Fingerprint retrieval: top-1 accuracy (\%) of identifying the source model of a query among the gallery, by
  Theta's mean-pooled latent, by the flattened weights and by a permutation-invariant spectral fingerprint. Chance is
  12.5\% for CNN and 10\% for ViT. Mean rank of the true model (1 is best; chance 4.5 and 5.5) in parentheses. Weights and
  spectral do not depend on Theta.}
  \label{tab:fingerprint}
  \footnotesize
  \setlength{\tabcolsep}{3pt}
  \begin{tabular}{@{}llrrr@{}}
    \toprule
    Query & Theta & Latents & Weights & Spectral \\
    \midrule
    CNN, permuted ($n{=}40$) & 200M & 22.5 (3.9) & 27.5 (3.7) & 100 (1.0) \\
    & 1B & 20.0 (4.3) & & \\
    & 3B & 17.5 (3.7) & & \\
    ViT, permuted ($n{=}20$) & 1B & 0 (6.0) & 30 (4.6) & 100 (1.0) \\
    ViT, fine-tune ($n{=}5$) & 1B & 100 (1.0) & 100 (1.0) & 100 (1.0) \\
    \bottomrule
  \end{tabular}
\end{table}

A permuted copy is retrieved at only 18--23\% on CNNs against 12.5\% chance, and never on the ViT (0 of 20, mean rank
6.0 of 10; Table~\ref{tab:fingerprint}). Raw weights retrieve it more often, at 28--30\%, and on the ViT the difference is
significant (6 of 20 vs 0 of 20, one-sided Fisher $p = 0.01$), although 0 of 20 is itself consistent with chance
(probability 0.12 at 10\%). On the ViT, Theta's fingerprint is therefore worse than its weight-space twin, in line with
the probe, where a permuted copy is farther from the original than an independently trained model (cosine 0.919 vs 0.930,
Table~\ref{tab:probe}). The spectral fingerprint retrieves every permuted copy (60 of 60). It succeeds by construction, and
that is the point: invariance to permutation is cheap to build in, and Theta does not learn it. Re-permuting a model's
units, which leaves its behaviour intact, would therefore hide it from Theta's fingerprint. Clean fine-tunes of a gallery
model are retrieved in 5 of 5 cases by all three, which supports the lineage use case for close derivatives. The fingerprint thus captures family and close lineage rather than
functional identity, and our results leave the post's domain-level clustering untouched. Our readout is the mean-pooled
latent that the post describes; a different readout could behave differently.

\subsection{Merging}
\label{sec:merging}

We interpolate between two networks $A$ and $B$ in four ways: (1)~weights (W), and weights after Re-Basin alignment
(RB-W); (2)~latents, $\dec\big((1-\alpha)z_A + \alpha z_B\big)$, with posterior-mean or refined latents; (3)~latents with a
residual correction,
\begin{equation}
  w(\alpha) = \lerp(w_A, w_B; \alpha) + \Big[\dec\big(\lerp(z_A, z_B; \alpha)\big) - \lerp\big(\dec(z_A), \dec(z_B); \alpha\big)\Big],
  \label{eq:residual}
\end{equation}
which makes both endpoints exact and so controls for Theta's lossy reconstruction; and (4)~Re-Basin + refined latents +
residual, the same after aligning $B$ to $A$, which gives the latent path every advantage the weight path has.

Because latent endpoints are reconstructions, raw midpoint accuracy would penalise latent paths for poor endpoints. We
therefore also report the share of the endpoints' above-chance accuracy lost at the midpoint,
\begin{equation}
  \text{lost} = \frac{\bar{a}_{\text{end}} - a_{0.5}}{\bar{a}_{\text{end}} - 10\%}, \label{eq:lost}
\end{equation}
where $\bar{a}_{\text{end}}$ is the mean endpoint accuracy of that path.

\begin{table*}[t]
  \caption{Test accuracy (\%) at the interpolation midpoint $\alpha = 0.5$, mean $\pm$ standard deviation over pairs; grey
  numbers in parentheses give the share of above-chance endpoint accuracy lost (Eq.~\ref{eq:lost}, \%). W and RB-W do not
  depend on Theta. Endpoints: CNN 65.8 / 65.2\%, ViT 85.2\% (mean of the merged models; the zoo mean is 85.4\%); latent endpoints are reconstructions (CNN 26--41\%, refined
  34--58\%). An output ensemble keeps 66--87\% throughout. ViT-1B rows use unrefined latents (refining a 21M-parameter ViT
  through Theta-1B takes about 12 minutes per model), so the refined column is empty and $^{*}$ marks the unrefined
  variant.}
  \label{tab:merge}
  \small
  \setlength{\tabcolsep}{4.5pt}
  \begin{tabular}{@{}llrrrrrr@{}}
    \toprule
    Setting & Theta & W & RB-W & Latents & Refined latents & Latents + residual & RB + refined + residual \\
    \midrule
    \multirow{3}{*}{\shortstack[l]{CNN, different seeds\\(4 pairs)}}
      & 200M & \multirow{3}{*}{13.4 $\pm$ 5.0\lost{94}} & \multirow{3}{*}{\textbf{33.6 $\pm$ 5.8}\lost{58}}
             & 10.0 $\pm$ 2.0\lost{100} & 9.9 $\pm$ 1.4\lost{100} & 11.0 $\pm$ 0.5\lost{98} & 22.1 $\pm$ 8.9\lost{78} \\
      & 1B   & & & 10.6 $\pm$ 2.6\lost{98} & 11.8 $\pm$ 3.9\lost{96} & 10.3 $\pm$ 1.4\lost{100} & 15.4 $\pm$ 3.9\lost{90} \\
      & 3B   & & & 11.5 $\pm$ 1.9\lost{95} & 10.8 $\pm$ 2.4\lost{98} & 11.3 $\pm$ 1.1\lost{98} & 14.3 $\pm$ 4.3\lost{92} \\
    \midrule
    \multirow{3}{*}{\shortstack[l]{CNN, shared first 20\%\\of training (4 pairs)}}
      & 200M & \multirow{3}{*}{\textbf{65.0 $\pm$ 0.7}\lost{0}} & \multirow{3}{*}{64.9 $\pm$ 0.6\lost{0}}
             & 27.5 $\pm$ 12.7\lost{22} & 31.9 $\pm$ 14.3\lost{27} & 50.8 $\pm$ 10.2\lost{26} & 45.9 $\pm$ 9.6\lost{35} \\
      & 1B   & & & 31.3 $\pm$ 4.7\lost{37} & 35.6 $\pm$ 4.9\lost{37} & 47.1 $\pm$ 6.0\lost{33} & 45.8 $\pm$ 5.9\lost{35} \\
      & 3B   & & & 29.0 $\pm$ 5.3\lost{42} & 34.9 $\pm$ 5.6\lost{47} & 44.2 $\pm$ 8.8\lost{38} & 40.0 $\pm$ 4.8\lost{46} \\
    \midrule
    ViT-S, different seeds (2 pairs) & 200M & 11.6 $\pm$ 0.3\lost{98} & 12.4 $\pm$ 2.9\lost{97} & 10.5 $\pm$ 0.7\lost{98}
      & 10.5 $\pm$ 0.9\lost{99} & 15.2 $\pm$ 1.3\lost{93} & 11.1 $\pm$ 1.5\lost{99} \\
    ViT-S, different seeds (1 pair) & 1B & 11.9\lost{97} & 14.4\lost{94} & 10.3\lost{99} & -- & 10.3\lost{100}
      & 10.0$^{*}$\lost{100} \\
    ViT-S, fine-tunes of one parent (3 pairs) & 1B & 84.6 $\pm$ 0.3\lost{0} & 84.6 $\pm$ 0.3\lost{0} & 62.3 $\pm$ 2.9\lost{3}
      & -- & 84.3 $\pm$ 0.0\lost{0} & 84.3 $\pm$ 0.0$^{*}$\lost{0} \\
    \bottomrule
  \end{tabular}
\end{table*}

\begin{figure}[t]
  \centering
  \includegraphics[width=\linewidth]{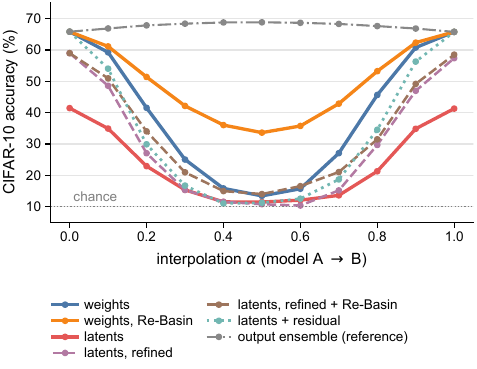}
  \caption{Interpolation between independently trained CNNs (Theta-3B, mean of 4 pairs). Every latent-space path
  collapses to chance, as plain weight interpolation nearly does (13\%); only Re-Basin alignment (orange) keeps part of the
  accuracy. Here the exact-endpoint path (teal, dotted) inherits the weight path's failure, so this setting shows only that
  latents do not remove the barrier; Figure~\ref{fig:merge_spawn} shows the informative case.}
  \Description{Line chart of CIFAR-10 accuracy against interpolation coefficient. Weights fall from 66\% to 13\% at the
  midpoint, Re-Basin weights to 34\%, and all latent paths to about 11\%; an output ensemble stays near 68\%.}
  \label{fig:merge_cnn}
\end{figure}

\begin{figure}[t]
  \centering
  \includegraphics[width=\linewidth]{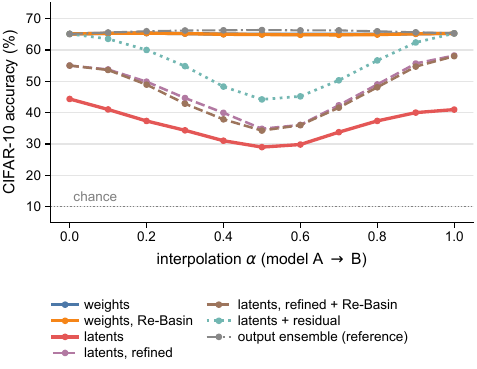}
  \caption{For linearly mode-connected CNN pairs (shared early training), weight interpolation is lossless (the weight and
  Re-Basin curves overlap), but latent interpolation introduces a barrier of its own (Theta-3B, mean of 4 pairs).}
  \Description{Line chart. Weight and Re-Basin weight interpolation stay flat at 65\%. Latents dip to 29\% at the midpoint,
  refined latents to 35\%, and latents with the residual correction from 65\% at the endpoints to 44\%.}
  \label{fig:merge_spawn}
\end{figure}

\paragraph{Independent seeds.} Between independently trained models, every unaligned latent path loses 93--100\% of its
above-chance accuracy at the midpoint, on the ViT and on CNNs at all three scales, whereas Re-Basin loses 58\% on CNNs
(Table~\ref{tab:merge}, Figure~\ref{fig:merge_cnn}). Plain weight interpolation fails here too (94\% lost), so this
setting shows only that latents do not \emph{remove} the barrier.

\paragraph{What the residual correction does and does not show.} At the midpoint, Eq.~\ref{eq:residual} equals weight
interpolation plus the decoder's nonlinearity term, $\dec(\lerp z) - \lerp \dec(z)$. Between independent seeds it
therefore inherits the weight path's failure (98\% lost vs 94\%) and is not independent evidence. The informative cases are
those where weight interpolation works, at least partly, because any loss on the residual path beyond the weight path's
must then come from the decoder term. There it does: for CNN pairs that share early training, weights lose nothing while
the residual path loses 26--38\% (Figure~\ref{fig:merge_spawn}); after Re-Basin alignment, where weight interpolation
partly works (58\% lost), the residual path with refined latents keeps 14--22\% against 33.6\% for the aligned weights. Unaligned latent paths on shared-training pairs lose 22--47\%, and the loss grows with Theta's size even as
reconstruction improves (CNN reconstruction accuracy 26 $\to$ 38 $\to$ 41\%). Wherever weight interpolation does not
already fail, decoding an interpolated latent adds a barrier of its own.

\begin{figure}[t]
  \centering
  \includegraphics[width=\linewidth]{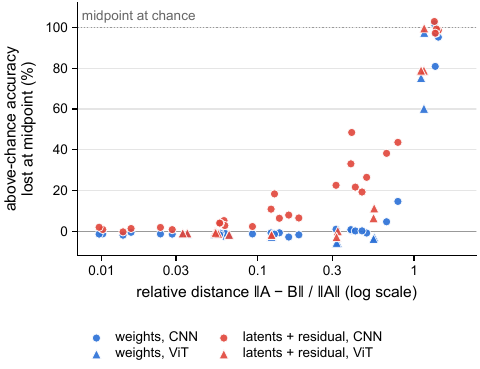}
  \caption{Share of above-chance accuracy lost at the midpoint against the endpoints' relative weight distance, for
  every Theta-1B pair: the original pairs (independent seeds, shared-training CNN pairs, ViT fine-tunes) and the controlled
  sweeps within each architecture (20 CNN pairs, 12 ViT pairs). Latent paths use the residual correction, so endpoints are
  exact. Within each architecture, latent interpolation degrades while weight interpolation is still lossless; the onset
  is earlier for the CNN (about 0.07) than for the ViT (about 0.5).}
  \Description{Scatter plot with a log-scaled x axis, one marker per pair, circles for CNN and triangles for ViT. Weights
  lose about 0\% up to distance 0.5, then 15\% at 0.8 for CNN and 60 to 75\% near 1.1 for ViT. CNN latents lose 1 to 4\%
  below 0.07, about 20\% near 0.4 and about 40\% above 0.6. ViT latents lose about 0\% up to 0.5 and 79\% near 1.1. At
  distances above 1.1 (independent seeds) all lose 80 to 100\%.}
  \label{fig:distance}
\end{figure}

\paragraph{Distance decides, within each architecture.} To separate distance from architecture, we ran a controlled
sweep within each architecture at Theta-1B. For
the CNN, for each of two parents, five pairs of children of one trunk branched after 500--9,500 of 10,000 training steps and
five fine-tunes of a trained parent for 30--3,000 steps (20 pairs, relative distance 0.01--0.79). For the ViT, six fine-tunes of
each of two zoo parents with learning rates $10^{-4}$--$3\cdot10^{-3}$ and 100--1,500 steps (12 pairs, 0.03--1.16). Weight
interpolation stays lossless over almost the whole range: the mean loss is below 0\% up to distance 0.9 on the ViT and 0.2 on
the CNN, and weights fail only at the largest distances (15\% at 0.8 on the CNN, 60--75\% near 1.1 on the ViT, 80--100\%
across independent seeds). Latent interpolation degrades earlier in both. On the
ViT, plain latent paths lose 7\%, 27\% and 55\% of their above-chance accuracy at distances 0.07--0.2, 0.2--0.5 and
0.5--0.9, while the exact-endpoint path stays lossless up to 0.5 and loses 9\% at 0.5--0.9 and 79\% above 0.9. On the CNN the
exact-endpoint path loses 2\% below 0.07, 9\% at 0.07--0.2, 21\% at 0.2--0.5 and 41\% at 0.5--0.9, so the onset is earlier
than on the ViT. Distance therefore does not explain everything: the architecture, and with it reconstruction quality
(CNN 26--41\%, ViT 64\% at 1B), shifts where latent interpolation starts to fail. Within each architecture, latent
interpolation works within a close lineage, the setting of Theta's lineage and fingerprinting use case, but degrades with
distance faster than interpolating the weights directly.

Our weight-space baseline is conservative: we did not apply REPAIR~\cite{jordan2023repair}, which corrects the variance
collapse that inflates interpolation barriers, nor learned alignment~\cite{navon2024equivariant}. Both would widen the
gap. Practical merging methods---feature-matching merges~\cite{stoica2024zipit}, task arithmetic~\cite{ilharco2023editing},
and interference-resolving merges~\cite{yadav2023tiesmerging}---assume aligned coordinates; on this evidence Theta's
latents do not supply them.

\subsection{Optimal Transport in Latent Space}
\label{sec:latent_ot}

Theta's authors suggested (personal communication) aligning networks with optimal transport (OT) in latent space before decoding, in the spirit of
LS-Merge~\cite{soro2026lsmerge} and OT fusion~\cite{singh2020model}. LS-Merge merges fine-tunes of a shared base, the
close-lineage setting where we too find latent interpolation nearly lossless, and uses OT to align latent distributions
across model families. Our failure case is different: unit permutations between independently trained networks. We
therefore ask whether Theta's latents give a better \emph{matching cost} than raw weights.

Theta tokenises SmallCNN one weight row per token (two for the third convolution), so the latents of a unit's row tokens
describe that unit; bias vectors are single tokens and are left out of every cost. We compare five hard matchings of
$B$'s units to $A$'s, each applied consistently in weight space: Re-Basin; layer-wise OT on weight rows, with columns
aligned by the previous layer's matching, which is hard OT fusion (W-seq); the same with the cost computed from
posterior-mean or refined latents, re-encoding $B$ after each layer so its columns are aligned (L-seq, Lq-seq); and OT on
the latents of the original $B$ (L-direct). We also merge purely in latent space, as LS-Merge would: $B$'s row-token
latents are permuted (hard) or transported by a Sinkhorn plan with barycentric projection (soft), then interpolated with
$z_A$ and decoded.

\begin{table}[t]
  \caption{Latent-space OT on 4 independent-seed CNN pairs. Midpoint accuracy (\%) of \emph{weight} interpolation after each
  matching (``Matched weights'', which measures matching quality) and of latent interpolation with the residual correction
  (``Latents + res.''). The two
  latent-only rows merge entirely in latent space (hard permutation, soft Sinkhorn transport); they have no exact
  endpoints, and their $B$ endpoint decodes at 9--12\%. The right block uses posterior-mean latents; for Re-Basin,
  Table~\ref{tab:merge} reports the refined variant (22.1 / 15.4 / 14.3).}
  \label{tab:latent_ot}
  \footnotesize
  \setlength{\tabcolsep}{2.6pt}
  \begin{tabular}{@{}lrrrrrr@{}}
    \toprule
    & \multicolumn{3}{c}{Matched weights} & \multicolumn{3}{c}{Latents + res.} \\
    \cmidrule(lr){2-4}\cmidrule(l){5-7}
    Matching cost & 200M & 1B & 3B & 200M & 1B & 3B \\
    \midrule
    Re-Basin & 33.6 & 33.6 & 33.6 & 24.6 & 17.7 & 15.4 \\
    W-seq & \textbf{37.1} & \textbf{37.1} & \textbf{37.1} & 25.4 & 18.0 & 16.0 \\
    L-seq & 27.2 & 27.2 & 31.2 & 22.1 & 17.1 & 14.9 \\
    Lq-seq & 24.0 & 29.9 & 32.2 & 18.3 & 18.0 & 16.8 \\
    L-direct & 19.2 & 22.6 & 20.6 & 16.2 & 16.3 & 13.7 \\
    \midrule
    Latent-only, hard & -- & -- & -- & 12.7 & 11.8 & 11.8 \\
    Latent-only, soft & -- & -- & -- & 14.2 & 10.2 & 13.0 \\
    \bottomrule
  \end{tabular}
\end{table}

Latents are a worse matching cost than weights at every scale (Table~\ref{tab:latent_ot}): weight interpolation after a
latent matching keeps 6--10 points less than after the same OT on weight rows, although the gap narrows with scale and
refined latents at 3B come within 1.4 points of Re-Basin. After any matching, latent interpolation still loses 86--93\% at
1B and 3B. Purely latent merges fail outright, and permuting $B$'s tokens inside latent space destroys $B$ itself (its
endpoint decodes at 9--12\% instead of 39--41\%): a token's latent is bound to its position and its model's other tokens,
so it cannot be moved like a weight row. The same binding explains the recovery of a known permutation (when $B$ is a random permutation of $A$): weight rows
recover 100\% of the units, latents matched directly only 40--43\%, and latents matched with $B$ re-encoded after each layer
90\% at 200M and 100\% at 1B and 3B. OT in latent space is a reasonable idea
for close lineages; across seeds, alignment is best done in weight space.

\subsection{A Language Model}
\label{sec:lm}

Language models make up a large part of Theta's training collection (20,000 of its 50,000 models are text
models~\cite{knyazev2026thetapaper}), so we repeat the fingerprinting and interpolation tests on the
held-out GPT-2 zoo released with Theta. Its models have GPT-2's architecture and tokenizer at small size (6 layers,
width 128, 7.75M parameters, output head tied to the token embedding) and were trained from scratch on LM1B; each model
has 50 checkpoints along its run. We measure next-token loss on 128 blocks of 1,024 tokens from the first 40,000
sentences of the LM1B training split, which the zoo did not train on ($4.69$ nats for \texttt{model\_00}, matching the
zoo's model card). The analogue of chance is the uniform predictor ($\ln 50257 = 10.83$ nats), so the share lost at the
midpoint is $(\mathcal{L}_{0.5} - \bar{\mathcal{L}}_{\text{ends}}) / (10.83 - \bar{\mathcal{L}}_{\text{ends}})$.
Theta reconstructs these models poorly: decoded endpoints score 7.5--9.3 nats with Theta-200M and 1B and 6.7--7.5 with 3B (the paper
reports 7.69, 7.55 and 6.49 on one model, against 4.75 for the original, with its own
evaluation~\cite{knyazev2026thetapaper}), so plain latent paths have little to lose and the exact-endpoint
path of Eq.~\ref{eq:residual} is the informative one. The full symmetry group is used throughout: residual-stream
features, MLP units, attention heads, and query/key and value dimensions within heads. Our Re-Basin for this model
matches all four by weight matching and recovers a planted permutation exactly.

\begin{table}[t]
  \caption{GPT-2 zoo. Top: top-1 retrieval of 20 permuted copies of the 10 zoo models (chance 10\%) and of their step-9,000
  checkpoints, by mean-pooled latent, flattened weights or sorted singular values. Bottom: share of the gain over the
  uniform predictor lost at the midpoint when interpolating a checkpoint at step 2,000--9,800 with the final checkpoint of
  the same run (models 0 and 6; 4 pairs per distance band; range over pairs). Distance is $\lVert A - B \rVert / \lVert A \rVert$
  with $A$ the final checkpoint, as in Figure~\ref{fig:distance}.}
  \label{tab:lm}
  \small
  \setlength{\tabcolsep}{4pt}
  \begin{tabularx}{\linewidth}{@{}Xrrr@{}}
    \toprule
    Fingerprint retrieval & Latents & Weights & Spectral \\
    \midrule
    Permuted copy, Theta-200M & 3/20 & 4/20 & 20/20 \\
    Permuted copy, Theta-1B & 4/20 & 4/20 & 20/20 \\
    Permuted copy, Theta-3B & 3/20 & 4/20 & 20/20 \\
    Step-9,000 checkpoint, all sizes & 10/10 & 10/10 & 10/10 \\
    \midrule
    Lost at midpoint, by distance & Weights & \multicolumn{2}{r}{Latents + res.: 200M / 1B / 3B} \\
    \midrule
    $< 0.15$ & 0\% & \multicolumn{2}{r}{0--3 / 0--14 / 0--18\%} \\
    $0.2$--$0.42$ & 0\% & \multicolumn{2}{r}{4--9 / 22--43 / 25--49\%} \\
    $0.52$--$0.76$ & 0--2\% & \multicolumn{2}{r}{11--18 / 44--51 / 49--59\%} \\
    \bottomrule
  \end{tabularx}
\end{table}

\paragraph{Fingerprints.} No Theta size maps a permuted copy to its original: latents retrieve 3--4 of 20, raw
weights 4 of 20, and sorted singular values 20 of 20 (Table~\ref{tab:lm}). The pooled latent of a permuted copy is barely closer
to its original than an independently trained model is (cosine 0.84 vs 0.83 at 200M, 0.47 vs 0.42 at 1B, 0.27 vs 0.20 at 3B). Later
checkpoints of the same run are retrieved every time by all three, as fine-tunes were on the ViT.

\paragraph{Interpolation along a lineage.} The lineage here is a different kind of closeness from the fine-tunes of
Figure~\ref{fig:distance}: checkpoints of one training run, which share initialisation, data order and optimiser
trajectory. Along a training run, weight interpolation loses at most 2\% of the gain at any
distance we tested. The exact-endpoint latent path loses little between nearby checkpoints and more with distance, up to
18\% with Theta-200M; with Theta-1B the loss rises faster, to 22--43\% at moderate distance and 44--51\% between step
2,000 and the end of the run, and with Theta-3B faster still (25--49\% and 49--59\%), although 3B reconstructs these
models best (6.7--7.5 nats against 7.5--9.3). Wherever weight interpolation works, the decoder term adds a barrier that grows with
distance, as on the CNN and the ViT, and it grows with Theta's size here as it did on the CNN (Section~\ref{sec:merging}).

\paragraph{Independent seeds.} For two seed pairs (one with identical hyperparameters), weight interpolation already
loses 57--67\% at the midpoint, Re-Basin reduces this to 48--56\%, and the exact-endpoint latent path loses 62--63\%
unaligned and 59--60\% after Re-Basin (Theta-200M). As on the CNN, this case only shows that latents do not remove the
barrier.

\subsection{Why? A Conjecture}
\label{sec:conjecture}

Exact reconstruction forces $\enc(w) \neq \enc(Pw)$ whenever $w \neq Pw$, so a reconstruction autoencoder cannot be
permutation-\emph{invariant}. It does not follow that its latents must follow the permutation. An encoder could in
principle output a split code $z = (c, g)$: a canonical part $c$ shared by $w$ and $Pw$, and a part $g$ recording the unit
order. Averaging the $c$ parts under a fixed $g$ would then merge networks without explicit alignment. The reconstruction
loss does not rule this out, but nothing in it rewards such a code, and Theta's design gives it no obvious place: each
token holds 256 weights of one row of one weight matrix (wide rows span several tokens), encoded with its
positional embedding, while a canonical code would require
agreeing on a unit ordering across all rows and layers of a model. Theta also encodes a network in windows of
up to 2,048 tokens, each on its own~\cite{knyazev2026thetapaper}. For models longer than one window, such as our ViT and
GPT-2, a code shared across the whole model therefore has no way to agree on one unit ordering across windows; SmallCNN (126 tokens) fits in one
window, where such a code is possible but not rewarded.

Our measurements fit the simplest outcome. Latents follow the permutation row by row and do not canonicalise
(Table~\ref{tab:probe}), so averaging unaligned latents behaves like averaging unaligned weights~\cite{entezari2022role},
and none of the symmetry metrics changes from 200M to 3B; on the language model, the decoder's own barrier grows
from 200M to 1B to 3B even as reconstruction improves (Section~\ref{sec:lm}). One related quantity does improve with scale: latents as
a cost for matching units (Section~\ref{sec:latent_ot}), though at 3B they still trail weights. We state the implication as
a conjecture, not a theorem:
\emph{under a per-row reconstruction objective, implicitly learned symmetry does not by itself produce symmetry-aware
operations such as merging or invariant fingerprints.} Objectives defined modulo symmetry (reconstruction up to
permutation, or functional losses), learned alignment~\cite{navon2024equivariant}, or architectures that build the
symmetry in~\cite{navon2023equivariant,zhou2023permutation,lim2024graph,kofinas2024graph} appear necessary.

\section{Sampling: The Prior and the Description Channel}
\label{sec:prior}

\emph{Question 2.} With merging ruled out, we turned to generation, starting with the most direct routes: sampling Theta's
prior, steering it with a description, and sampling a prior fitted to encoded latents.

\subsection{The Built-in Prior}
A VAE~\cite{kingma2014autoencoding} with a usable prior would allow sampling networks, optionally steered by a
description. We decode latents drawn from $\mathcal{N}(0, I)$ (and shell-normalised versions) for SmallCNN, with the
learned null description or random description vectors.

\begin{table}[t]
  \caption{Built-in prior and description sensitivity (SmallCNN, CIFAR-10; chance 10\%). Std ratio: weight standard
  deviation of prior samples relative to trained models. Desc.: accuracy of decoded real latents with the null and with a
  random description, and the relative weight change the description causes.}
  \label{tab:prior}
  \small
  \begin{tabular}{@{}lrrrr@{}}
    \toprule
    & \multicolumn{2}{c}{Prior samples} & \multicolumn{2}{c}{Real latents} \\
    \cmidrule(lr){2-3}\cmidrule(l){4-5}
    Theta & Std ratio & Acc. & Desc.\ null $\to$ rand. & $\Delta w$ \\
    \midrule
    200M & 0.043 & 10.0\% & 28.0 $\to$ 18.3 & 26\% \\
    1B   & 0.045 & 10.0\% & 40.1 $\to$ 37.3 & 20\% \\
    3B   & 0.038 & 10.0\%$^{\dagger}$ & 32.3 $\to$ 22.7 & 40\% \\
    \bottomrule
  \end{tabular}\\[2pt]
  {\footnotesize $^{\dagger}$Maximum over samples 15.3\%.}
\end{table}

Prior samples decode to near-zero weights at every scale (Table~\ref{tab:prior}). A 512-dimensional description vector
\emph{optimised on training data} for 300 steps leaves the loss at the uniform-guess level. The decoder is sensitive to
the channel---random descriptions move the weights by 20--40\%---but the channel only modulates latents that already
encode a network. This failure is expected: with KL weights of $\beta = 2\cdot10^{-4}$ to $6\cdot10^{-4}$, the aggregate
posterior need not resemble $\mathcal{N}(0, I)$~\cite{higgins2017beta}. The fair test is a prior fitted to the encoded
latents. Theta's authors show a local benefit of the KL term: it widens the
region around a network's embedding that still decodes to a working network (with noise of scale 0.2, an ImageNet
ResNet-18 decoded by Theta-3B keeps 46.8\% top-1 with the KL term against 29.2\% without)~\cite{knyazev2026thetapaper}. Our test
concerns the global prior, from which the paper does not sample.

\subsection{A Fitted Prior}
Following hyper-representation sampling~\cite{schurholt2022hyperrepresentations}, we fit a Gaussian with the sample
covariance to Theta-1B latents of a zoo and decode samples, drawn as $\mu + X_c^{\top}\varepsilon / \sqrt{n-1}$ with
$X_c$ the centred data matrix and $\varepsilon \sim \mathcal{N}(0, I_n)$. The control is the same Gaussian fitted directly
to the zoo's weights. On the 16 CIFAR-10 SmallCNNs, which all solve the same task, we fit across all models, across the 8
seeds, and within each pair that shares early training. On the 240-model CIFAR-100 task zoo we fit across all models.

\begin{table}[t]
  \caption{Accuracy (\%) of samples from a Gaussian fitted to each zoo (32--64 samples per fit, 8 per pair), mean $\pm$
  standard deviation; ranges over pairs in parentheses. References: CIFAR-10 trained models 65.5\%, their decoded latents
  41.0\%, refined 50.9\%. On the task zoo, trained models reach 69.0\% on their task and the base with a random head
  reaches 20.2\% best-task accuracy. Samples decode at 0.76--1.07$\times$ natural weight scale.}
  \label{tab:fitted}
  \small
  \setlength{\tabcolsep}{4pt}
  \begin{tabularx}{\linewidth}{@{}Xrrr@{}}
    \toprule
    Gaussian fitted to & Weights & Latents & Refined \\
    \midrule
    CIFAR-10, all 16 models & 11.2 $\pm$ 2.2 & 10.5 $\pm$ 1.5 & 10.1 $\pm$ 1.6 \\
    CIFAR-10, 8 independent seeds & 11.7 $\pm$ 3.0 & 10.5 $\pm$ 1.9 & 11.0 $\pm$ 2.2 \\
    CIFAR-10, within a shared-training pair (mean of 4) & \textbf{57.5} {\scriptsize(49--62)} & 36.5 {\scriptsize(31--43)}
      & 37.9 {\scriptsize(37--40)} \\
    CIFAR-100 task zoo, best accuracy over 240 tasks & 21.4 $\pm$ 2.6 & 19.4 $\pm$ 2.7 & -- \\
    \bottomrule
  \end{tabularx}
\end{table}

Fitting the prior fixes the scale problem, so the built-in prior's failure was indeed a prior mismatch. It does not make
Theta a sampler (Table~\ref{tab:fitted}). Across independently trained models, samples are at chance in both spaces: a
Gaussian over unaligned models mixes their units, the problem from Question~1 again. Within a linearly mode-connected
pair, weight-space samples work (57.5\%) and latent samples work less well (about 37\%), below even the decoded latents
themselves. A Gaussian fitted to two models has a rank-one covariance, so its samples lie on the line through the pair;
this setting therefore largely repeats the interpolation result of Section~\ref{sec:merging} rather than testing sampling
on its own. On the task zoo, whose models differ mainly in arbitrarily ordered class heads, neither space beats a random
head. In every setting we tried, a fitted latent prior helps only where a weight-space prior already works, and less.

\section{Text-Conditioned Generation: Latents vs Weights}
\label{sec:generation}

\emph{Question 3.} Unconditional sampling does not work, so we train our own description-to-network generators and ask
whether Theta's latent space is a better \emph{target} than raw weights.

\paragraph{Zoo.} A SmallCNN base pretrained on 80 ``seen'' CIFAR-100 classes; 240 training tasks, each an ordered
10-class subset fine-tuned from the base (68.8\%). Test tasks: \emph{testA}, new combinations of seen classes;
\emph{testB}, 5 seen + 5 never-seen classes.

\paragraph{Description.} The ordered class names, embedded per class with MiniLM~\cite{wang2020minilm}. Latents are
decoded residually, $w = w_{\text{base}} + \dec(z) - \dec(z_{\text{base}})$, which lifts the latent ``oracle'' (true
latents, decoded) from 45--53\% to 51--55\%.

\paragraph{Generators, identical in both spaces.} Kernel ridge regression to the whole model; a structured generator
mapping each class embedding to its head row (or head-row token latent), other parameters at the training mean; and the
structured generator with an MLP trained end-to-end on task cross-entropy, backpropagating through the frozen decoder in
the latent case (``functional''). This follows the classic zero-shot recipe of predicting classifier weights from class
semantics~\cite{frome2013devise,ba2015predicting}; unlike generative weight models such as G.pt~\cite{peebles2022learning}
or parameter diffusion~\cite{wang2024neural}, the generators are deliberately simple so that the two output spaces can be
compared directly.

\paragraph{Baselines.} Training from scratch; base with a fresh head; the nearest training task by class-name similarity;
and a \emph{text-free} baseline that restricts the base's own 80-way head to the task's classes.

\begin{table*}[t]
  \caption{Zero-shot accuracy (\%) on 30 held-out tasks per split; $\pm$ is the half-width of a 95\% bootstrap CI over
  tasks; paired weight/latent entries have half-widths of 1.4--2.9 points. Per-class columns give accuracy within the
  10-way task; chance 10\%. ``--'' marks entries that are undefined (the text-free baseline needs every class to be seen;
  ridge and the two non-text baselines have no per-class output).}
  \label{tab:gen}
  \small
  \begin{tabular}{@{}lrrrr@{}}
    \toprule
    Initialisation & testA (seen) & testB & testB, unseen classes & testB, seen classes \\
    \midrule
    Base + fresh head & 9.8 $\pm$ 0.9 & 10.1 $\pm$ 1.1 & -- & -- \\
    Nearest training task & 21.2 $\pm$ 1.5 & 20.2 $\pm$ 1.9 & -- & -- \\
    Text-free: base 80-way head, restricted & 65.8 $\pm$ 1.7 & -- & -- & -- \\
    \midrule
    Ridge, weights / latents & 27.0 / 17.2 & 25.8 / 16.5 & -- & -- \\
    Structured ridge, weights / latents & 57.4 / 20.5 & 43.4 / 19.2 & 23.6 / 15.2 & 63.6 / 24.0 \\
    Functional, weights / latents (through Theta) & \textbf{67.3} / 66.1 & \textbf{48.7} / 48.3 & 23.8 / 23.1 & 73.6 / 73.5 \\
    \midrule
    Latent oracle / true task model & 51.4 / 67.5 & 54.6 / 69.9 & 54.7 / 69.2 & 54.4 / 70.6 \\
    \bottomrule
  \end{tabular}
\end{table*}

\begin{figure}[t]
  \centering
  \includegraphics[width=\linewidth]{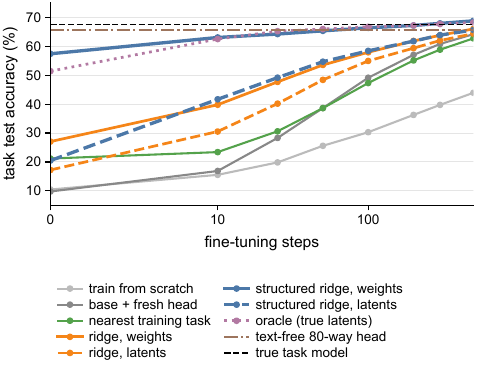}
  \caption{Fine-tuning from each initialisation on testA. With linear generators, latent targets (dashed) start far below
  their weight-space counterparts (solid), despite a latent oracle of 51\%. The text-free baseline (brown dash-dot) starts
  above every linear generator on these seen classes (65.8\% vs 57.4\%).}
  \Description{Line chart of task test accuracy against fine-tuning steps on a symlog axis. Structured ridge on weights
  starts at 57\%, ridge on weights at 27\%, and their latent counterparts at 21\% and 17\%. The text-free baseline is a
  flat line at 66\% and the true task model at 68\%.}
  \label{fig:gen_testA}
\end{figure}

\begin{figure}[t]
  \centering
  \includegraphics[width=\linewidth]{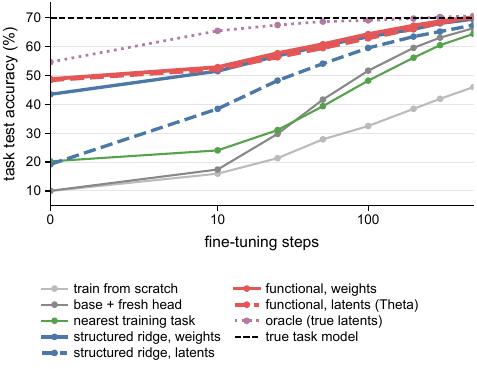}
  \caption{Fine-tuning on testB. Generators trained through the task loss (red): the latent and weight versions start and
  stay together, while the structured linear generator still shows the latent penalty (blue dashed).}
  \Description{Line chart. Functional generators in weight and latent space both start near 48\% and overlap throughout.
  Structured ridge on weights starts at 43\% and on latents at 19\%.}
  \label{fig:gen_testB}
\end{figure}

Three results stand out (Table~\ref{tab:gen}, Figures~\ref{fig:gen_testA} and~\ref{fig:gen_testB}).

\paragraph{Latents are entangled.} Inserting a task's \emph{true} head into an otherwise averaged model retains 41.6\%
accuracy in weight space but only 27.6\% in latent space. A token's latent decodes correctly only in the context of its
own model's other latents. The structured generator's weight--latent gap is 37.0 points on testA (95\% CI 34.6--39.3).

\paragraph{Near parity under functional training.} Optimised through the decoder, the latent generator comes within 1.2
points of the weight generator on testA (paired 95\% CI 0.7--1.6; small but resolvable) and is indistinguishable on testB
(0.4, CI $-0.3$ to 1.0). It even exceeds Theta's round-trip ceiling. The decoder is an adequate parameterisation, but it
confers no advantage, and training costs about $25\times$ more ($\approx$10\,min vs 23\,s).

\paragraph{The bottleneck is not the weight representation.} On seen classes the text-free baseline already reaches
65.8\%; the best text-conditioned generator adds 1.5 points (CI 1.0--2.0). On never-seen classes every text-conditioned
method plateaus near 23\% (chance 10\%, trained models 69\%), identically in both spaces. Functional training improves
seen classes (63.6 $\to$ 73.6) but not unseen ones.

Pooled sentence embeddings of the whole description reduce zero-shot accuracy to chance in both spaces, because pooling
discards which output unit belongs to which class---a caution for single-vector description conditioning of the kind
Theta uses.

\section{Weight-Only Auditing: A Preliminary Study}
\label{sec:auditing}

\emph{Question 4.} We report this study as preliminary: it is too small to rank methods, but it exposes two
evaluation pitfalls (Section~\ref{sec:lessons}). If Theta does not help write models, perhaps it helps read them: weights that a learned prior
reconstructs poorly are unusual by construction. We test whether Theta's per-token reconstruction error can act as a
``retina'' for auditing: detecting a planted behaviour, and localising the edited layer, from weights alone.

We plant BadNets backdoors~\cite{gu2017badnets} (a $3\times3$ corner patch mapping to class 0) by fine-tuning either the
full model or one layer (\texttt{blocks.6.mlp} for ViT). Every backdoored child is paired with a clean fine-tune. Attack
success is 82--96\% (full) and 55--95\% (single-layer), against about 3\% for clean controls.

\paragraph{Controls matter.} With clean controls trained by the identical recipe, the \emph{total magnitude} of the
weight change alone separates backdoored from clean children perfectly (AUROC 1.00) on both CNN and ViT: backdoor
fine-tunes simply move weights farther. We therefore build \emph{magnitude-matched} controls: per backdoored child, a
clean fine-tune whose global relative weight change matches within about 1\%.

With the parent available, a weight diff plus the top-singular-value share of $\Delta w$ detects every backdoor (AUROC
1.00), reflecting the low-rank character of backdoor updates~\cite{tran2018spectral}. The interesting case is weights
only, as with weight-analysis detectors such as MNTD~\cite{xu2021detecting} and Universal Litmus
Patterns~\cite{kolouri2020universal}.

\begin{table*}[t]
  \caption{Single-layer backdoors vs magnitude-matched clean edits on the held-out ViT zoo (5 vs 5; leave-one-parent-out
  logistic regression). $p$ is the exact one-sided Mann--Whitney probability of reaching that AUROC by chance; with 5 vs 5,
  AUROC moves in steps of 0.04. Mean rank: rank of the edited layer among 152 tensors, averaged over the backdoored models (1 is best). Chance of
  ranking the edited layer first: 0.13 of 5. Cost: time to compute the features for one model (statistics on CPU; the row-PCA bases are fitted once, about 1\,s per
  reference model; Theta-1B on the MPS GPU).}
  \label{tab:audit}
  \small
    \begin{tabular}{@{}lrcrr@{}}
    \toprule
    Features (weights only) & AUROC ($p$) & Edited layer ranked first & Mean rank & Cost per model \\
    \midrule
    Crude weight statistics & 0.84 (0.048) & backdoor 0/5, clean 0/5 & 2.8 & 19\,ms \\
    Spectral statistics & \textbf{1.00} (0.004) & backdoor 2/5, clean 1/5 & 1.7 & 0.33\,s \\
    Row-PCA prior (per layer, from other parents) & \textbf{1.00} (0.004) & backdoor 0/5, clean 0/5 & 23.9 & 24\,ms \\
    Theta per-tensor error & 0.96 (0.008) & backdoor 3/5, clean 0/5 & 8.4 & 52\,s \\
    Theta per-tensor latents & \textbf{1.00} (0.004) & backdoor 2/5, clean 0/5 & 2.0 & 52\,s \\
    \bottomrule
  \end{tabular}
\end{table*}

\begin{figure*}[t]
  \centering
  \includegraphics[width=\textwidth]{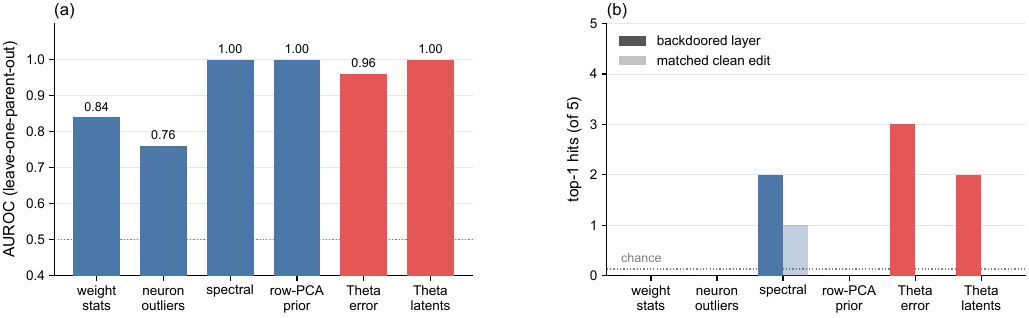}
  \caption{Weight-only auditing on the held-out ViT zoo (5 single-layer backdoors vs 5 magnitude-matched clean edits).
  (a)~Detection AUROC. (b)~How often each method ranks the edited layer first, for backdoored (dark) and clean (light)
  edits. Theta features (red) detect and localise the backdoors without the parent, but spectral statistics and a
  16-dimensional per-layer PCA prior (blue) match detection at 160--2,000$\times$ lower cost. Neuron-outlier features
  reach AUROC 0.76 ($p = 0.111$).}
  \Description{Two bar charts. Left: AUROC of 0.84 for weight statistics, 0.76 for neuron outliers, 1.00 for spectral
  statistics, 1.00 for the row-PCA prior, 0.96 for Theta error and 1.00 for Theta latents. Right: edited layer ranked first
  in 2 of 5 backdoored models for spectral statistics (1 of 5 clean), 3 of 5 for Theta error and 2 of 5 for Theta latents;
  zero for the others.}
  \label{fig:audit}
\end{figure*}

Theta's error responds to backdoor edits and not to same-size clean edits (3/5 vs 0/5 ranked first; one-sided Fisher
$p = 0.08$), plausibly through the same low-rank structure: concentrated updates create atypical rows that a learned prior
reconstructs poorly (Table~\ref{tab:audit}, Figure~\ref{fig:audit}). Theta's features therefore work. The study cannot,
however, rank the methods: with 5 vs 5, four of them reach AUROC 1.00, which is a ceiling rather than a tie, and the
localisation comparison with spectral statistics (3/5 vs 2/5, $p = 0.5$) has no power. Spectral statistics also have
the best mean rank of the edited layer (1.7, against 2.0 and 8.4 for Theta's features). What it does show is that cheap,
row-permutation-invariant statistics are a necessary baseline: they reach the same ceiling at 160--2,000$\times$ lower
cost (0.33\,s and 24\,ms per model, against 52\,s for Theta). Separating the methods would need harder attacks (smaller triggers, lower poison rates, blended or adaptive
triggers) and at least 20 models per class. On CNNs Theta never exceeded the baselines, and no method detected full-model backdoors from weights
alone. One asymmetry favours the baselines: the row-PCA prior is fitted on other parents from the same zoo, whereas Theta
never saw this zoo.

\section{Discussion}
\label{sec:discussion}

\paragraph{What Theta's latent space is.} Across our studies Theta behaves as a high-capacity code that follows the
permutation and whose geometry follows raw weight geometry. That suits reconstruction and work within a lineage: a model
and its fine-tunes are encoded in the same basis, and interpolating between them in latent space is nearly lossless. For
latent operations, symmetry-dependent tasks (merging, sampling across seeds, invariant fingerprints) are no easier than in
weight space, latents are contextually entangled, and functional training through the decoder recovers only near parity.

\paragraph{Scale helped little here.} Theta's authors find that bigger models do better on most of their
tasks~\cite{knyazev2026thetapaper}, and reconstruction improves from 200M to 3B in our tests too, and so do latents as a cost for
matching units (refined latents: 24.0 $\to$ 32.2\% after matching, against 33.6\% for Re-Basin), but the symmetry metrics and
latent merging do not, consistent with our conjecture (Section~\ref{sec:conjecture}). Promising alternatives include permutation-quotient
reconstruction losses, functional (output-matching) objectives, explicitly equivariant or graph encoders, and stronger KL
regularisation for generation; a post-hoc Gaussian prior alone was not enough.

\paragraph{Auditing and repair.} When the parent is known, a weight diff with a spectral feature already detects and
localises the edits we planted; without it, cheap statistics match Theta. Verified \emph{repair}---for example, localised
editing in the spirit of ROME~\cite{meng2022locating}---therefore needs no learned weight prior for this class of attack,
and we leave it to future work.

\section{Lessons for Evaluating Weight-Space Models}
\label{sec:lessons}

Each of the following pitfalls changes a conclusion in this paper when it is ignored, and we expect them to apply to
weight-space models in general:
\begin{enumerate}
  \item \textbf{Magnitude confounds.} Models with a planted behaviour often differ from controls in edit size. Without
  magnitude-matched controls, a detector of edit size scores perfectly.
  \item \textbf{Knowledge-free baselines.} A description-to-model generator must beat what the base already knows (here,
  its own 80-way head) before credit goes to the description.
  \item \textbf{Cheap statistical priors.} Compare a learned weight prior with per-layer PCA and spectral statistics fit on
  reference models; they are row-permutation-invariant and nearly free.
  \item \textbf{Seen vs unseen breakdowns.} Aggregate zero-shot numbers mix memorised and generalised classes; per-class
  splits reveal the latter.
  \item \textbf{Normalise for endpoint quality.} A latent path between lossy reconstructions has less accuracy to lose.
  Report barriers relative to the endpoints, and include a variant whose endpoints are exact.
  \item \textbf{Know what a correction inherits.} A residual correction that makes latent endpoints exact also inherits
  the weight path; it is informative only where the weight path succeeds.
  \item \textbf{The same operation on weights.} Every latent-space method needs its weight-space twin: the same generator,
  the same fitted prior, the same interpolation.
\end{enumerate}

\section{Limitations}
\label{sec:limitations}

\paragraph{Scale.} Vision networks of 14.7k to 21M parameters on CIFAR-family data and one 7.75M-parameter language
model, tested only for fingerprinting and interpolation (and for independent seeds only at 200M). The ViT zoo was not run at 3B, where the authors report their best
reconstruction (73.3\%)~\cite{knyazev2026thetapaper}. Behaviour on large language models,
which make up a large part of Theta's training collection, is untested here.

\paragraph{Sample size.} 5 vs 5 ViT children per auditing subset; 2--4 merge pairs per setting in
Table~\ref{tab:merge}, which the distance sweeps complement with 20 CNN and 12 ViT pairs; 30 tasks per generation split;
2--6 seeds for the positive control; and mostly single runs. Tables give standard deviations, bootstrap CIs or exact $p$-values; small effects could be
missed.

\paragraph{Native text pathway.} Not evaluated with its intended embedding model.

\paragraph{Merging baseline.} ViT Re-Basin alignment covered the residual stream and MLP units, not attention heads, and
fails across ViT seeds; no REPAIR was applied anywhere.

\paragraph{Fitted prior.} Gaussian fits only; richer densities (mixtures, kernel density estimates, diffusion) could do
better in either space.

\paragraph{Attack coverage.} One attack family, one localised layer, no adaptive attacker, and a ceiling effect at
5 vs 5 that prevents ranking methods. AUROCs pool leave-one-parent-out scores across folds.

\paragraph{Distribution shift.} Theta reconstructs SmallCNN at 26--41\%, the ViT at 64\% (Theta-1B) and the GPT-2
zoo at 6.7--9.3 nats against 4.7 for the originals. Our comparisons
are relative to the same operation on weights and normalised by endpoint quality, but models closer to Theta's training
distribution, especially larger language models, remain untested.

\section{Conclusion}
\label{sec:conclusion}

Theta convincingly learns to \emph{reconstruct} networks across architectures, improves with scale, and supports
interpolation within a close lineage. What it learns appears to be a reconstruction-faithful code that follows weight
geometry rather than a semantically organised or symmetry-quotiented space. Merging, sampling, linear generation and
fingerprinting were not easier in its latent space than the same operations on weights, and in a preliminary auditing study
cheap statistics reached the same ceiling as Theta's features; where Theta matched weight-space methods it cost
substantially more. Fingerprinting and lineage interpolation behave the same way on a small language model, where the
decoder's barrier grows from 200M to 3B even as reconstruction improves. We conjecture that these are properties of the per-row, windowed reconstruction
design more than of scale. The next generation of weight-space foundation models may need objectives defined modulo
symmetry and function, and its evaluations will need weight-space twins, magnitude-matched controls and strong
statistical baselines.

\begin{acks}
We thank the Theta authors for releasing their checkpoints, inference library and held-out evaluation zoo, which made this
study possible on a single laptop, and for their valuable feedback on an earlier draft, including the suggestion to test
optimal transport in latent space.
\end{acks}

\bibliographystyle{ACM-Reference-Format}
\bibliography{references}

\appendix

\section{How the Studies Arose}
\label{app:motivation}

These studies were not planned as a suite. Each grew out of the previous result. Theta's appeal is that a trained network
becomes a point in a learned space where one might merge, sample, steer or inspect models more easily than in raw
parameters. Its authors also made an unusual design bet: rather than build permutation symmetry into the architecture, as
many weight-space models do~\cite{navon2023equivariant,zhou2023permutation}, they let Theta learn it from 50,000 models.
That bet makes a testable prediction, and it is where we began.

\begin{enumerate}
  \item \textbf{Symmetry.} If Theta has learned permutation symmetry, latent averaging should merge networks. Weight
  averaging fails for independently trained models because their hidden units are ordered arbitrarily; Git
  Re-Basin~\cite{ainsworth2023git} aligns units first. A latent space that had absorbed the symmetry would make alignment
  unnecessary, so merging directly tests the design bet.
  \item \textbf{Sampling.} If the latents are not symmetry-aware, are they at least a good \emph{generative} space? Theta's
  authors suggest that sampling functional networks from the latent space might one day replace training. We tried its
  prior first, then a prior fitted to encoded latents.
  \item \textbf{Generation.} Is Theta's latent space a better \emph{target} for a description-to-classifier generator we
  train ourselves? This revives predicting classifier weights from class semantics~\cite{ba2015predicting}, with Theta as
  the output space and the same generator on raw weights as the control.
  \item \textbf{Auditing.} If Theta is no better for \emph{writing} models, is it better for \emph{reading} them? Weights a
  learned prior reconstructs poorly are unusual by construction, which suggested Theta as a ``retina'' for auditing
  downloaded models with no provenance.
\end{enumerate}

\paragraph{When we stopped.} Each study asked whether a latent-space operation beats the equivalent operation on weights,
not merely whether it works. Before the final auditing round we fixed a kill criterion: if cheap weight
statistics matched Theta, we would stop rather than scale up. They did, so we stopped. We report the negative results
together because they share a cause, and together they describe what a reconstruction-trained latent space is.

\section{Reproducibility}
\label{app:repro}

All experiments use the public Theta checkpoints, the held-out ViT and GPT-2 zoos, CIFAR-10/100 and LM1B from Hugging
Face. Code
and result files are available from the author on request. The code has one folder per study with scripts, reports and
result files; every figure in this paper is regenerated from those result files by \texttt{paper/figures/make\_figures.py}.

\begin{lstlisting}
pip install wsl-theta==1.0.2 torch==2.15.0 torchvision==0.29.2 timm==1.0.32 numpy==2.5.5 scipy==1.18.1 \
  pandas==3.1.2 matplotlib==3.11.2 transformers==5.27.0 safetensors==0.8.0 huggingface_hub==2.7.0
# 1. symmetry, merging, same-task fitted prior
cd code/01_symmetry_merging
python train_cnn_zoo.py && bash run_round2.sh && python analyze.py && python merge_stats.py
python posthoc_prior_samezoo.py --theta 1B
# 2. prior, description channel, task-zoo fitted prior, generation
cd ../02_generation
python probe_description.py && python build_zoo.py && python encode_zoo.py && python gen_eval.py
python base80_select.py && python func_gen.py && python analyze_func.py && python gen_stats.py
python posthoc_prior.py --theta 1B
# 3. auditing
cd ../03_auditing
python plant.py --arch vit --parents 5 --seeds 1 && python plant_matched_vit.py
python features.py --arch vitm && python detect.py --arch vitm && python baselines.py --arch vitm --root .
# 4. Additional experiments (from code/01_symmetry_merging; zoo_bd = the auditing study's fine-tuned ViT children)
cd ../01_symmetry_merging
python latent_opt_replicate.py --theta 200M --seeds 2001,2002,2003,2004,2005,2006   # positive control
python latent_opt_replicate.py --theta 1B --seeds 2001,2002,2003
python latent_opt_replicate.py --theta 3B --seeds 2001,2002
for t in 200M 1B 3B; do python fingerprint_retrieval.py --arch cnn --theta $t; done
python fingerprint_retrieval.py --arch vit --theta 1B --perms 2 --zoo_bd ../03_auditing/zoo_bd
python fingerprint_spectral.py --arch cnn
python fingerprint_spectral.py --arch vit --perms 2 --zoo_bd ../03_auditing/zoo_bd
for t in 200M 1B 3B; do python latent_ot_merge.py --theta $t; done && python latent_ot_summary.py
python distance_sweep.py --arch cnn
python distance_sweep.py --arch vit --parents 0 --tag _p0 && python distance_sweep.py --arch vit --parents 1 --tag _p1
# 5. GPT-2 zoo (language model)
for t in 200M 1B 3B; do python gpt2_study.py fingerprint --theta $t && python gpt2_study.py sweep --theta $t; done
python gpt2_study.py merge --theta 200M
python vit200m_diag.py 0 1 2
# figures for this paper
cd ../.. && python paper/figures/make_figures.py
\end{lstlisting}

Seeds are fixed in each script (zoo seeds 0--7; sampling and bootstrap seed 0; positive-control seeds 2001--2006 for
200M, 2001--2003 for 1B and 2001--2002 for 3B). Checkpoint revisions: theta-200M
\texttt{1ca50ef}, theta-1B \texttt{93e5337}, theta-3B \texttt{c77103e}, eval-zoo-vit-cifar10 \texttt{c199795}, eval-zoo-gpt2-lm1b \texttt{84ac019},
all-MiniLM-L6-v2 \texttt{1110a24}. The ViT merges additionally run \texttt{run\_merge.py} with \texttt{--no\_refine};
the full command list, including data download and the parent--child ViT merge, is included with the code.

\end{document}